\documentclass[letterpaper,10pt,conference]{ieeeconf}
\IEEEoverridecommandlockouts
\usepackage{microtype}
\usepackage{cite}
\usepackage{url}
\usepackage{amsmath,amssymb,graphicx,tikz}
\usetikzlibrary{arrows.meta}
\title{EgoFusion: Joint Head--Wrist Visual-Inertial Odometry in the Wild}
\author{%
  Jiahao~Ai$^{1}$, Kai~Shi$^{1}$, Hairong~Qu$^{1}$, Hongyu~Ma$^{1}$, Yongsong~Yang$^{1}$,\\
  Zhikang~Su$^{1}$, Ziran~Yin$^{2}$, Junfeng~Xiong$^{3}$, Shiqi~Zhao$^{1}$, and Peng~Yin$^{1,*}$%
  \thanks{$^{1}$City University of Hong Kong.}%
  \thanks{$^{2}$The Hong Kong University of Science and Technology (Guangzhou).}%
  \thanks{$^{3}$CyberOrigin.}%
  \thanks{{\fontfamily{cmtt}\selectfont jiahaoai2-c@my.cityu.edu.hk}\quad{\fontfamily{cmtt}\selectfont pengyin@cityu.edu.hk}}%
  \thanks{\textit{$^{*}$Peng Yin is the corresponding author.}}%
}

\begin{document}
\bstctlcite{EgoFusionBibStyle}
\microtypesetup{activate=false}
\maketitle
\thispagestyle{empty}
\pagestyle{empty}
\begin{abstract}
Recording human manipulation in the wild offers a scalable way to collect diverse demonstrations for robot learning. Capturing both scene context and fine-grained hand--object interactions motivates the combined use of head- and wrist-mounted cameras. However, spatial and temporal misalignment hinders accurate fusion of these views. We therefore present EgoFusion, a joint visual--inertial odometry (VIO) system that aligns a head-mounted rig and two wrist cameras. EgoFusion uses forearm kinematics to predict wrist and elbow motion from wrist VIO. By matching these predictions to joint detections in head camera images, it jointly estimates all three trajectories and both clock offsets without additional on-site setup. Furthermore, we introduce an offline back-substitution module designed to reduce drift accumulated while both joints are out of view. On 15 motion capture sequences, root mean square errors were 5.70\,cm in head--wrist translation and \mbox{\textbf{3.63\textdegree}} in rotation. The mean absolute clock offset error was 3.56\,ms. Across 32 in-the-wild recordings totaling 6.35~hours, wrist position coverage rose from 85.65\% with head camera detections alone to 98.71\% with EgoFusion.
\end{abstract}
\begingroup
\setlength{\dbltextfloatsep}{.95\baselineskip plus 5pt minus 3pt}
\begingroup
\setlength{\parskip}{0pt plus 2pt}
\section{Introduction}
\suppressfloats[t]

A key challenge in robot learning is collecting manipulation demonstrations across diverse tasks and environments~\cite{Kareer2024EgoMimic,Hoque2025EgoDex}. Head-mounted cameras provide an egocentric view of everyday manipulation, enabling the collection of such demonstrations at scale in the wild.

Although head-mounted cameras provide a broad view of the workspace, they may fail to capture the fine details of hand--object interactions~\cite{Baulig2019Egocentric}. Furthermore, the wearer's hands may be occluded or move out of the field of view~\cite{Zhang2025HaWoR,Ohkawa2023AssemblyHands}. To address these limitations, recent studies have combined head- and wrist-mounted cameras to capture both scene context and fine-grained hand--object interactions~\cite{Zhou2026TouchAnything,Li2026TouchScale}.

\setlength{\textfloatsep}{0.92\baselineskip plus 2pt minus 3pt}
\begin{figure}[t]
\centering
\includegraphics[width=\columnwidth]{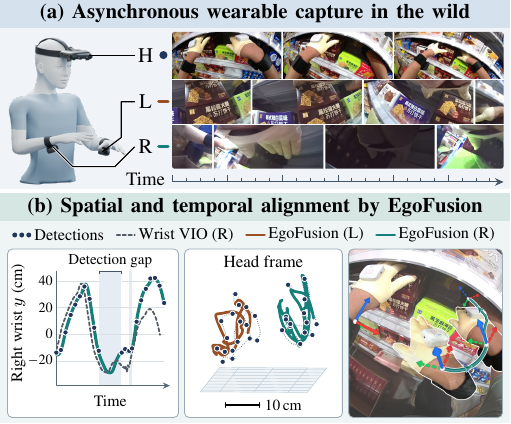}
\caption{EgoFusion recovers synchronized 6-DoF poses for all three devices in a common frame, enabling continuous wrist tracking. The 3-D trajectories and wrist detections are shown schematically.}
\label{fig:teaser}
\end{figure}

However, reconstructing hands in 3-D~\cite{Suzuki2026EgoWrist} or estimating object poses~\cite{Banerjee2025HOT3D} from these views requires knowing the relative camera poses at each exposure. Since the head and wrists move independently, a fixed calibration cannot provide these poses. Visual--inertial odometry (VIO)~\cite{Leutenegger2015OKVIS} tracks each device in its own frame, but the trajectories drift independently~\cite{Patel2023COVINSG,Qin2018VINS}. Moreover, identical timestamps on separate clocks can refer to different instants~\cite{Suzuki2026EgoWrist}. Both spatial and temporal alignment must therefore be maintained throughout a recording (Fig.~\ref{fig:teaser}).

A calibration fixture establishes only the initial alignment~\cite{Wang2024DexCap}. Other systems require markers and a shared trigger~\cite{Wei2026HiFiUMI} or a common map~\cite{Yang2026KIWI}. Collaborative simultaneous localization and mapping (SLAM) systems match static features across devices~\cite{Schmuck2021COVINS,Patel2023COVINSG}. However, large differences in viewpoint and scale hinder feature matching between head and wrist cameras. Even reliable matches provide no direct constraint on clock offsets because the same static landmark can be observed at different times.

\begin{figure*}[!t]
\centering
\begin{minipage}{.96\linewidth}
\input{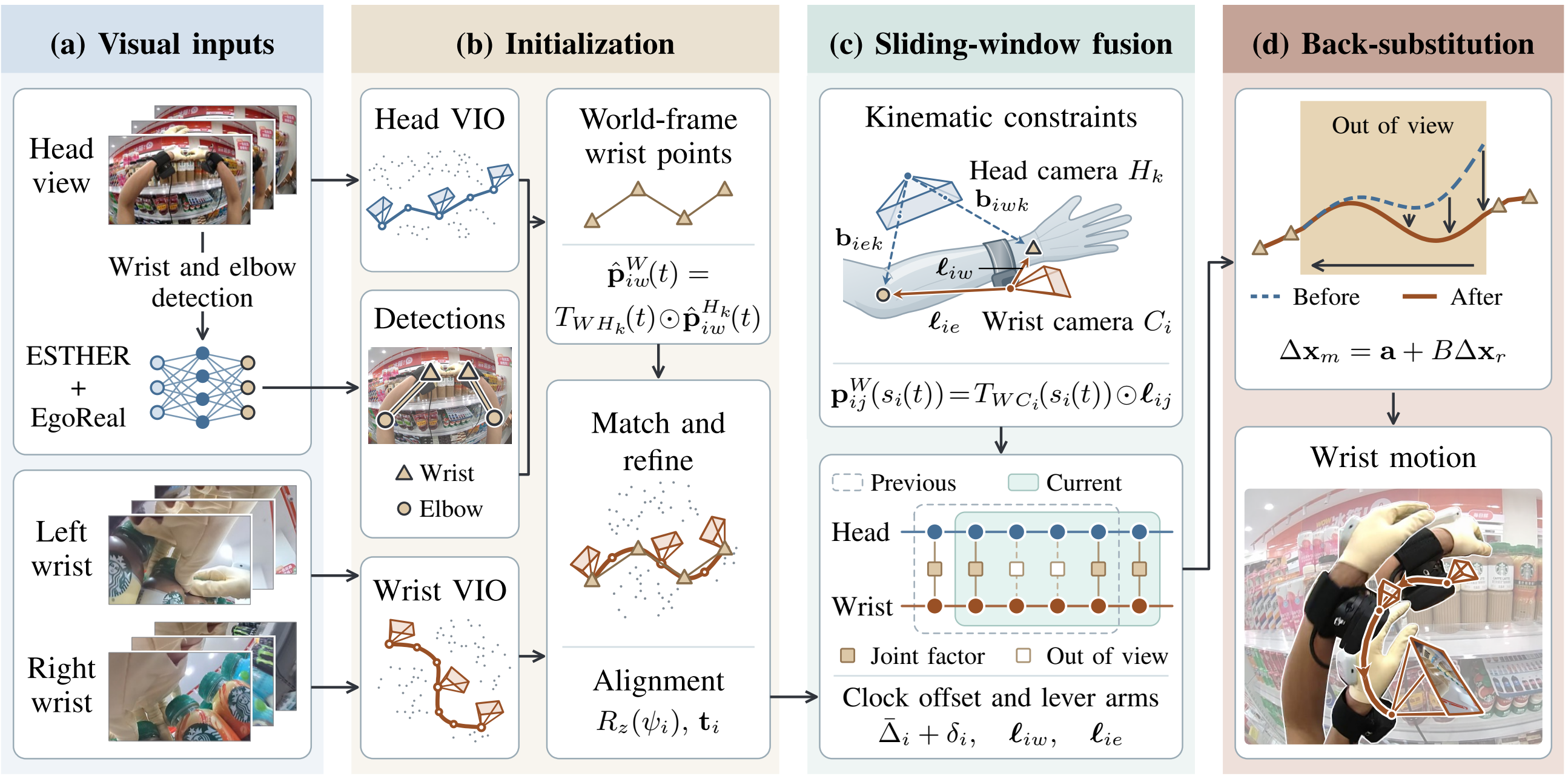}%
\end{minipage}
\caption{Overview of EgoFusion. Following initialization, EgoFusion exploits wrist and elbow observations to jointly estimate all three device trajectories and both clock offsets. Offline back-substitution propagates corrections to marginalized poses.}
\label{fig:system}
\end{figure*}

To overcome these limitations, we exploit forearm kinematics to constrain both relative camera poses and clock offsets (Fig.~\ref{fig:system}). The wrist and elbow remain approximately fixed relative to a camera secured to the forearm. Wrist VIO can therefore predict the motion of both joints. A clock offset can shift the predicted bearing of a moving joint at a given head exposure. Comparing predicted and observed bearings allows us to estimate residual clock offsets and limit relative drift. Elbow observations still constrain the relative pose when the wrist is occluded.

If neither joint is visible, poses affected by drift may leave the sliding window before observations resume. We retain the affine relation between state increments at marginalization to propagate later corrections to these poses.

Our contributions are threefold.
\begin{itemize}
\item We develop \emph{EgoFusion}, a joint VIO system for spatial and temporal alignment of head and wrist cameras without prebuilt maps, external markers, or prescribed calibration motions.
\item \begingroup\interlinepenalty=10000 We derive constraints from wrist and elbow bearings to jointly estimate six-degree-of-freedom (6-DoF) trajectories, residual clock offsets, and joint positions in the wrist camera frames.\par\endgroup
\item We use offline back-substitution to reduce drift in poses marginalized while both joints are out of view.
\end{itemize}

On 15 motion capture sequences, EgoFusion achieved root mean square errors of 5.70\,cm in head--wrist translation and $3.63^\circ$ in rotation. The mean absolute clock offset error was 3.56\,ms. Across 32 in-the-wild recordings spanning 6.35~hours, EgoFusion raised wrist position coverage from 85.65\% with head camera detections alone to 98.71\%. These results demonstrate accurate alignment in controlled experiments and robust wrist tracking in the wild.

\par\endgroup

\section{Related Work}
\label{sec:related-work}

\subsection{Head--Wrist Camera Systems}

Combining head and wrist views for 3-D reconstruction requires spatial and temporal alignment of the cameras.

For temporal alignment, the most direct approach is hardware synchronization. HiFi-UMI~\cite{Wei2026HiFiUMI} uses a shared trigger, and Nymeria~\cite{Ma2024Nymeria,DeTone2026NymeriaPlus} distributes a common timing signal. Other systems synchronize streams in software. EgoTouch~\cite{Zhou2026TouchAnything} samples the latest images and tactile measurements at 30\,Hz, whereas CoMaR~\cite{Zuo2026CoMaR} timestamps all streams with one clock. Independent recordings can be aligned using a handclap (MultiEgoView~\cite{Hollidt2024EgoSim}), ambient sound (KIWI~\cite{Yang2026KIWI}), or a time-coded QR sequence (EgoWristReal~\cite{Suzuki2026EgoWrist}).

For spatial alignment, many systems require additional setup before recording. DexCap~\cite{Wang2024DexCap} initializes three tracking cameras on a chest-mounted rack. The wearer then transfers two cameras to the gloves. CoMaR~\cite{Zuo2026CoMaR} uses three Vive trackers, one on the head and one on each wrist. Other systems use visual markers. HiFi-UMI~\cite{Wei2026HiFiUMI} uses head-mounted cameras to localize marker cubes attached to both hands, whereas KIWI~\cite{Yang2026KIWI} localizes both wrist cameras in a shared map and uses a head-mounted ArUco marker to track an optional head camera. Dedicated calibration procedures, external trackers, and visual markers can complicate data collection in the wild.

\subsection{Multi-Device Localization and Joint VIO}

Multi-agent SLAM systems can align trajectories by merging local maps. CCM-SLAM~\cite{Schmuck2019CCM} and COVINS~\cite{Schmuck2021COVINS} detect overlap through place recognition. COVINS-G~\cite{Patel2023COVINSG} estimates relative poses from 2-D feature matches across agents. Nymeria~\cite{Ma2024Nymeria} links head and wrist maps through loop closures and jointly refines them using visual--inertial bundle adjustment. For head and wrist cameras, however, large viewpoint differences hinder matching, and static features do not directly constrain clock offsets.

Observations of moving agents can constrain both relative poses and clock offsets. Wen et al.~\cite{Wen2024Mutual} combine inter-robot bearings with odometry, while CT-RIO~\cite{Lu2026CTRIO} fuses bearings, ultra-wideband ranges, and inertial measurements. In our setting, this approach requires a model relating the observed wrist and elbow motion to that of the wrist camera.

Another way to constrain relative motion is to exploit the kinematics of an articulated body. Dual-VIO~\cite{Xu2024DualVIO} uses joint angles and arm kinematics to couple the VIO estimators on a mobile manipulator's base and end effector. Our wearable setup lacks joint angle measurements. EgoWrist~\cite{Suzuki2026EgoWrist} instead models the wrist joint as approximately fixed in the wrist camera frame. However, it assumes synchronized videos and keeps the head trajectory and wrist camera rotations fixed during refinement.

Using forearm kinematics, EgoFusion jointly estimates all three trajectories and both residual clock offsets from wrist and elbow bearings.

\section{Method}
\label{sec:method}

\subsection{System Overview and Problem Formulation}

EgoFusion uses two stereo pairs on a head-mounted rig and one hand-facing monocular camera on each wrist (Fig.~\ref{fig:teaser}(a)). We use the forward-facing pair for odometry. We detect the wrist and elbow using the stereo pair that best captures both joints. Each device has its own inertial measurement unit (IMU) and clock. We precalibrate camera intrinsics and sensor extrinsics within each device.

Given the image and IMU streams, our goal is to estimate all three 6-DoF trajectories and the offset of each wrist clock relative to the head clock. The head rig defines a gravity-aligned world frame $W$. Let $T_{AB}\in\mathrm{SE}(3)$ map coordinates from $B$ to $A$. For device $d\in\{H,L,R\}$ (head, left wrist, right wrist), $B_d$ denotes its IMU frame and $T_{WB_d}(\cdot)$ its trajectory.

\begingroup\interlinepenalty=10000 Let $t$ denote a head camera exposure time on the head IMU clock. The same instant on wrist IMU clock $i\in\{L,R\}$ is
\begin{equation}
 s_i(t)=t+\bar{\Delta}_i+\delta_i,
 \label{eq:wrist-time}
\end{equation}
where $\bar{\Delta}_i$ is the nominal offset from the Network Time Protocol (NTP) and $\delta_i$ is the residual offset to be estimated. The pose of wrist camera $C_i$ relative to head camera $H_k$ is
\begin{equation}
 T_{H_k C_i}(t)=T_{H_k B_H}\,T_{WB_H}^{-1}(t)\,
 T_{WB_i}\bigl(s_i(t)\bigr)\,T_{B_i C_i},
 \label{eq:head-wrist-pose}
\end{equation}
where $T_{H_k B_H}$ and $T_{B_i C_i}$ are the calibrated extrinsics.\par\endgroup

Local VIO based on VINS-Fusion~\cite{VINSFusionSoftware} tracks each device. We use wrist observations to align the wrist trajectories with $W$, then jointly refine all trajectories and clock offsets. To correct drift accumulated while the wrist and elbow are out of view, we update earlier poses offline by back-substitution.

\subsection{Cross-Device Geometric Constraints}
\label{sec:cross-device}

To constrain relative poses and clock offsets, we compare wrist and elbow bearings predicted by wrist VIO with head camera observations.

\subsubsection{Forearm Kinematics}
Because each wrist camera is secured to the forearm, the wrist ($j=w$) and elbow ($j=e$) positions in $C_i$ remain approximately constant. We estimate these lever arms $\boldsymbol{\ell}_{ij}\in\mathbb R^3$ jointly with the trajectories. At wrist IMU time $s$, the joint position in $W$ is
\begin{equation}
 \mathbf p^W_{ij}(s)=T_{WC_i}(s)\odot\boldsymbol{\ell}_{ij},
 \label{eq:arm-point}
\end{equation}
where $T_{WC_i}(s)=T_{WB_i}(s)T_{B_iC_i}$ and $T\odot\mathbf x=R\mathbf x+\mathbf t$ for $T=(R,\mathbf t)$. Rotation about a stationary wrist can displace the elbow. Elbow observations thus constrain forearm orientation even when the wrist is occluded.

\subsubsection{Spatial and Temporal Constraints}
At each head exposure, the clock offset determines when to sample the wrist trajectory. Using the poses interpolated at $t$ and $s_i(t)$ in~\eqref{eq:head-wrist-pose}, we predict the joint position and bearing in $H_k$,
\begin{equation}
 \mathbf q_{ijk}=T_{H_k C_i}(t)\odot\boldsymbol{\ell}_{ij},\qquad
 \hat{\mathbf b}_{ijk}=\frac{\mathbf q_{ijk}}{\|\mathbf q_{ijk}\|}.
 \label{eq:prediction}
\end{equation}
With trajectories and lever arms fixed, the sensitivity of the predicted bearing to $\delta_i$ is
\begin{equation}
 \frac{\partial\hat{\mathbf b}_{ijk}}{\partial\delta_i}
 =\frac{I-\hat{\mathbf b}_{ijk}\hat{\mathbf b}_{ijk}^{\top}}{\|\mathbf q_{ijk}\|}
 R_{H_k W}(t)\,\dot{\mathbf p}^{W}_{ij}\bigl(s_i(t)\bigr),
 \label{eq:bearing-time}
\end{equation}
where $\dot{\mathbf p}^{W}_{ij}$ is the joint velocity in $W$ and $R_{H_k W}$ rotates it into $H_k$. Only the velocity component perpendicular to the viewing ray contributes to~\eqref{eq:bearing-time}. At constant joint velocity in $W$, a fixed translation of the wrist trajectory can mimic a time shift. Changes in speed or direction help resolve this ambiguity.

\subsubsection{Wrist and Elbow Observation Factors}
We project ESTHER's 3-D wrist estimate~\cite{Ma2026ESTHER} into both stereo images. EgoReal~\cite{EgoReal} provides 2-D elbow keypoints. For each observed bearing $\mathbf b_{ijk}$, the angular residual is
\begin{equation}
 \mathbf r_{ijk}(t)=\frac{1}{\sigma_{jk}}
 \operatorname{Log}_{\mathbf b_{ijk}}\!\left(\hat{\mathbf b}_{ijk}\right),
 \label{eq:bearing}
\end{equation}
where $\sigma_{jk}$ is the angular noise scale and $\operatorname{Log}_{\mathbf b_{ijk}}$ maps the predicted bearing to the tangent plane of the unit sphere at $\mathbf b_{ijk}$. Because the two wrist bearings share a single stereo estimate, we scale their stacked residual by $1/\sqrt{2}$.

\subsection{Head--Wrist Initialization}
\label{sec:head-wrist-init}

We initialize each wrist independently. Since $W$ and the local wrist VIO frame $V_i$ are metric and gravity-aligned, only yaw $\psi_i$ and translation $\mathbf t_i$ remain unknown.

Let $\mathcal T_i$ denote the stereo detection times for wrist $i$ over a short interval. Using the head poses, we transform each detected wrist position into $W$ to obtain $\hat{\mathbf p}_{iw}^{W}(t)$. In $V_i$, we predict wrist positions from~\eqref{eq:arm-point} with a nominal lever arm. We pair predictions with detections using $\bar{\Delta}_i$ and solve
\begin{equation}
\begin{aligned}
 &\min_{\psi_i,\,\mathbf t_i}\ \sum_{t\in\mathcal T_i}
 \rho_{\mathrm{init}}\!\left(\|\mathbf e_i(t)\|_2^2\right),\\
 &\mathbf e_i(t)=R_z(\psi_i)\,\mathbf p_{iw}^{V_i}(t+\bar{\Delta}_i)
 +\mathbf t_i-\hat{\mathbf p}_{iw}^{W}(t),
\end{aligned}
\label{eq:wrist-init}
\end{equation}
where $R_z$ denotes rotation about the vertical axis and $\rho_{\mathrm{init}}$ penalizes squared position error. An error in the clock offset can bias the alignment by pairing positions from different instants. Horizontal wrist motion during ordinary manipulation can constrain yaw without a prescribed calibration motion.

We refine the alignment using the wrist residuals in~\eqref{eq:bearing} and transform the wrist states into $W$. We then initialize $\boldsymbol{\ell}_{ie}$ from the aligned poses and stereo elbow observations.

\subsection{Joint Visual--Inertial Optimization}
\label{sec:joint-vio}

We jointly optimize all device states in a sliding window. At frame $n$, the IMU state of device $d$ is
\begin{equation}
 \mathbf x_{dn}=\bigl(T_{WB_d,n},\mathbf v_{dn},
 \mathbf b^a_{dn},\mathbf b^g_{dn}\bigr),
 \label{eq:device-state}
\end{equation}
where $\mathbf v_{dn}$ is the velocity in $W$ and $\mathbf b^a_{dn}$ and $\mathbf b^g_{dn}$ are the accelerometer and gyroscope biases, respectively.

The active state of each device and the joint state are
\begin{equation}
\begin{aligned}
 \mathcal X_d &= \bigl(\{\mathbf x_{dn}\}_n,\{\lambda_{df}\}_f,\tau_d\bigr),\\
 \mathcal X &= \bigl(\{\mathcal X_d\}_{d\in\{H,L,R\}},
 \{\delta_i,\boldsymbol{\ell}_{iw},\boldsymbol{\ell}_{ie}\}_{i\in\{L,R\}}\bigr).
\end{aligned}
\label{eq:state}
\end{equation}
Here, $\lambda_{df}$ denotes the inverse depth of feature $f$. Within device $d$, the camera--IMU offset $\tau_d$ relates camera time $u_d$ to IMU time $u_d+\tau_d$~\cite{Qin2018TemporalCalibration}. Thus, head camera time $u_H$ corresponds to wrist camera time $s_i(u_H+\tau_H)-\tau_i$.

We add wrist and elbow factors to the local VIO objectives~\cite{Leutenegger2015OKVIS,Qin2018VINS} and solve
\begin{equation}
\begin{aligned}
 \min_{\mathcal X}\quad & E_{\mathrm{prior}}
 +\sum_{d\in\{H,L,R\}}\bigl(E_{\mathrm{vis}}^d+E_{\mathrm{imu}}^d\bigr)\\
 &+\sum_{(i,j,t)\in\mathcal O}\rho\!\left(\|\mathbf r_{ij}(t)\|_2^2\right).
\end{aligned}
\label{eq:joint}
\end{equation}
$E_{\mathrm{prior}}$ combines marginalization and calibration priors. The prior on $\bar{\Delta}_i+\delta_i$ is centered at $\bar{\Delta}_i$. The local costs penalize reprojection and IMU preintegration errors~\cite{Forster2017Preint}. For each accepted observation $(i,j,t)\in\mathcal O$, $\mathbf r_{ij}(t)$ stacks the residuals in~\eqref{eq:bearing} across available head cameras. We apply the Huber loss $\rho$ to its squared norm.

Each bearing thus links the head pose at $t$ to the wrist pose at $s_i(t)$. When neither joint is observed, local VIO continues to track each device, but relative drift can accumulate.

\subsection{Backward Trajectory Refinement}
\label{sec:backward}

Earlier poses may leave the sliding window before either joint reappears. The marginalization prior in~\eqref{eq:joint} carries past information into the active window. To propagate corrections in the opposite direction, we store the affine relation between marginalized and retained state increments~\cite{Dellaert2017Graphs,Kaess2012ISAM2}.

Let $\mathbf x_m$ denote the states to be marginalized and $\mathbf x_r$ the retained states coupled to them. We linearize the factors involving $\mathbf x_m$ at $(\bar{\mathbf x}_m,\bar{\mathbf x}_r)$. Given $\Delta\mathbf x_r$, we solve
\begin{equation}
 \min_{\Delta\mathbf x_m}
 \bigl\|\mathbf e+J_m\Delta\mathbf x_m+J_r\Delta\mathbf x_r\bigr\|_2^2,
 \label{eq:conditional-ls}
\end{equation}
where $\mathbf e$ stacks the weighted residuals and $J_m$ and $J_r$ are the corresponding Jacobians. In scaled local coordinates, the pseudoinverse $J_m^\dagger$ yields the minimum-norm update
\begin{equation}
\begin{aligned}
 \Delta\mathbf x_m &= \mathbf a+B\Delta\mathbf x_r,\\
 \mathbf a &= -J_m^\dagger\mathbf e,\qquad B=-J_m^\dagger J_r.
\end{aligned}
\label{eq:conditional}
\end{equation}
We store $\mathbf a$, $B$, and both linearization points at each step.

Starting from the final optimized window, we apply~\eqref{eq:conditional} offline in reverse order of elimination to recover
\begin{equation}
 \mathbf x_m^\star=\bar{\mathbf x}_m\boxplus
 \bigl[\mathbf a+B(\mathbf x_r^\star\boxminus\bar{\mathbf x}_r)\bigr].
 \label{eq:recover}
\end{equation}
Here, $\boxminus$ computes local increments in the coordinates of~\eqref{eq:conditional}, and $\boxplus$ applies them. Each recovered state can serve as a retained state in an earlier window. This recursion allows later observations of either joint to correct drift across gaps longer than the window without relinearizing eliminated factors.

\par\endgroup
\begingroup
\setlength{\parskip}{0pt plus 3pt}
\section{Motion Capture Evaluation}
\label{sec:mocap}

\subsection{Experimental Setup and Evaluation Protocol}

To evaluate spatial and temporal alignment, we recorded 75\,min of everyday object manipulation. The 15 evaluation sequences totaled 61.6\,min. We used the following setup.

\emph{Sensors.} The head rig used two stereo pairs (onsemi AR0234CS), one facing forward ($1920 \times 1200$) and one facing downward ($1280 \times 960$). Each wrist carried a monocular camera (SmartSens SC233HGS, $1920 \times 1200$). All cameras operated at 30\,Hz and all IMUs (TDK ICM-42688-P) at 300\,Hz.

\emph{Motion capture.} A 120\,Hz Vicon system (nominal area $153.6\,\mathrm{m}^2$) tracked camera poses using reflective markers and provided wrist joint positions from its skeleton model. We derived reference clock offsets by aligning each device's IMU stream with its Vicon trajectory.

\begin{table*}[t]
\centering
\caption{Results on 15 motion capture sequences.}
\label{tab:mocap-main}
\small
\setlength{\tabcolsep}{3pt}
\renewcommand{\arraystretch}{1.16}
\newcommand{\msep}{\noalign{\vskip 1.2pt\hrule height .32pt\vskip 1.2pt}}
\newcommand{\mnum}[1]{\makebox[2.4em][r]{#1}}
\begin{tabular*}{\linewidth}{@{\extracolsep{\fill}}l*{7}{c}@{}}
\noalign{\hrule height .8pt\vskip 1pt}
 & \multicolumn{2}{c}{Head motion} & \multicolumn{2}{c}{Wrist motion} & \multicolumn{3}{c}{Head--wrist relative pose}\\
\cline{2-3}\cline{4-5}\cline{6-8}
Method & Cov.$\,\uparrow$ & RPE$_{\rm 1s}\,\downarrow$ & Cov.$\,\uparrow$ & RPE$_{\rm 1s}\,\downarrow$ & Cov.$\,\uparrow$ & T-RMSE$\,\downarrow$ & R-RMSE$\,\downarrow$\\ \msep
VINS-Fusion & \mnum{80.66} & \mnum{1.54} & \mnum{39.62} & \mnum{17.49} & --- & --- & ---\\
ORB-SLAM3 & \mnum{72.45} & \mnum{1.59} & \mnum{8.59} & \mnum{16.78} & --- & --- & ---\\
COVINS-G & \mnum{51.84} & \mnum{5.23} & \mnum{35.40} & \mnum{20.75} & \mnum{0.96} & \mnum{75.78} & \mnum{\textbf{3.50}}\\ \msep
EgoFusion w/o elbows & \mnum{\textbf{99.86}} & \mnum{2.77} & \mnum{81.64} & \mnum{13.71} & \mnum{81.20} & \mnum{22.16} & \mnum{3.60}\\
EgoFusion w/o back-substitution & \mnum{91.67} & \mnum{\textbf{1.11}} & \mnum{74.39} & \mnum{\textbf{11.89}} & \mnum{74.37} & \mnum{12.74} & \mnum{4.79}\\
\textbf{EgoFusion (full)} & \mnum{\textbf{99.86}} & \mnum{1.63} & \mnum{\textbf{94.04}} & \mnum{12.03} & \mnum{\textbf{94.01}} & \mnum{\textbf{5.70}} & \mnum{3.63}\\
\noalign{\vskip 1pt\hrule height .8pt}
\end{tabular*}
\par\smallskip
{\footnotesize Coverage (\%), distances (cm), angles ($^\circ$).\par}
\end{table*}

\emph{Baselines.} We evaluated VINS-Fusion~\cite{VINSFusionSoftware} and ORB-SLAM3~\cite{Campos2021ORBSLAM3} independently on each device, so neither provided a common frame. COVINS-G~\cite{Patel2023COVINSG} used VINS-Fusion front ends. Stereo detections from ESTHER~\cite{Ma2026ESTHER} served as both a wrist position baseline and input to EgoFusion.

\emph{Coverage.} For each device, coverage is the fraction of head camera exposures with a valid pose. We count each wrist separately. The denominator includes exposures before initialization and those without Vicon data. Head--wrist coverage requires valid poses for both devices in a common frame and a valid relative pose~\eqref{eq:head-wrist-pose} at the same exposure.

\emph{Accuracy.} We used Vicon data to derive reference values for the following four quantities.
\begin{itemize}
\setlength{\itemsep}{1pt}
\setlength{\parsep}{0pt}
\item \emph{Relative pose.} We computed translational and rotational root mean square errors (T-RMSE and R-RMSE) wherever both an estimate and a reference were available, including exposures without wrist detections.
\item \emph{Clock offsets.} We computed the mean absolute error (MAE) of the inter-IMU offset $\bar{\Delta}_i+\delta_i$ across all 30 wrist tracks.
\item \emph{Device motion.} We computed the root mean square of the translational relative pose error (RPE)~\cite{Sturm2012RPE,Zhang2018Trajectory} on each device's pose pairs $1.00\pm0.02$\,s apart.
\item \emph{Wrist position.} We compared EgoFusion and ESTHER in the head frame on shared exposures and evaluated EgoFusion alone when ESTHER missed a wrist.
\end{itemize}

\begin{figure}[t]
\centering
\input{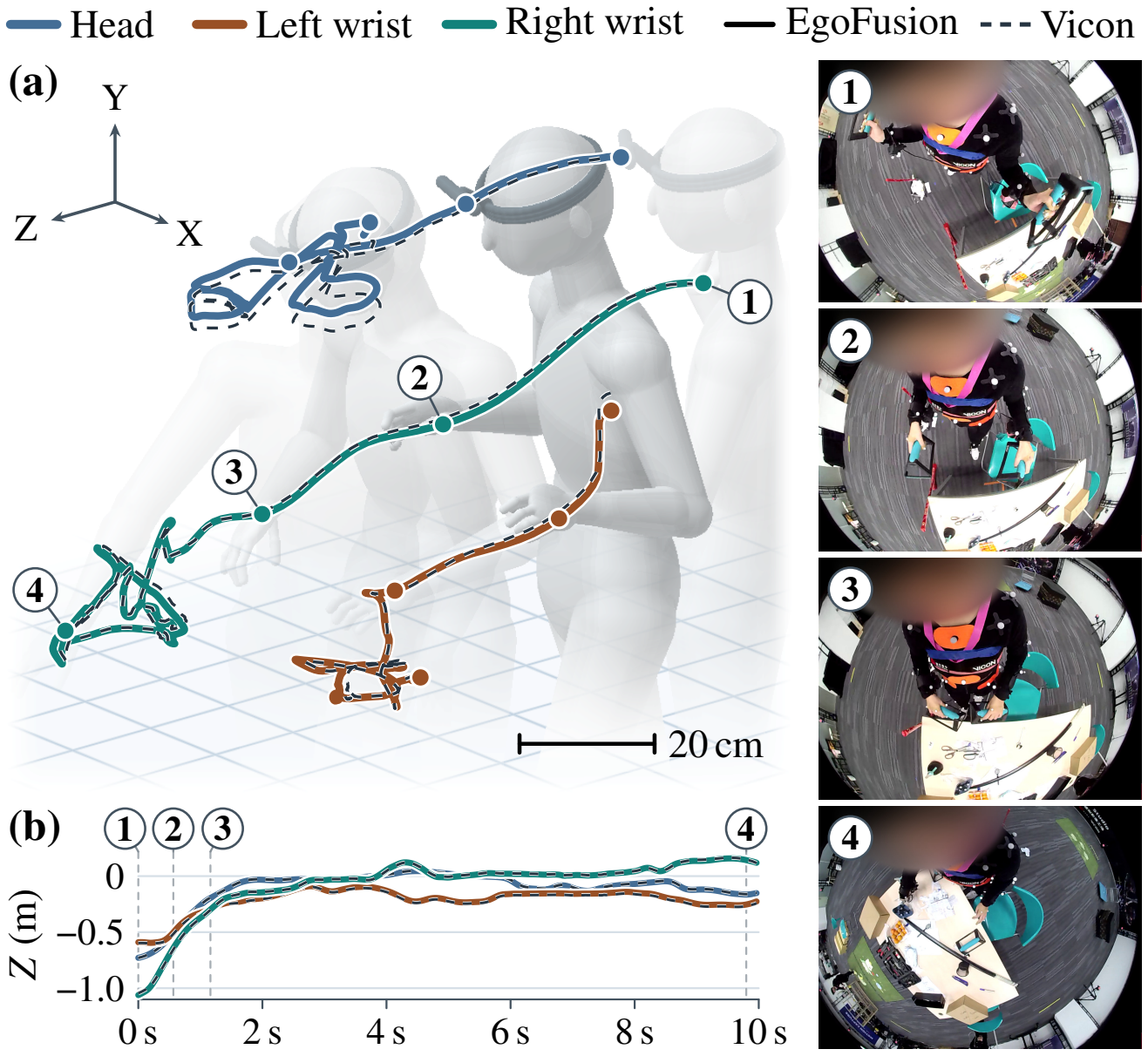}
\caption{(a) Head and wrist joint trajectories. (b) $Z$ coordinates over time. We aligned all tracks to Vicon using the initial head pose.}
\label{fig:mocap-trajectories}
\end{figure}

We retained the longest continuous ORB-SLAM3 track per device and sequence and computed COVINS-G RPE at optimized keyframes. Using Vicon, we excluded tracks that failed to recover from abrupt jumps or from position errors above 10\,m lasting at least 1\,s. For device motion, we scored EgoFusion wrist poses from 70\,ms after initialization, using forward estimates when refined poses were unavailable.

\subsection{Head--Wrist Alignment}

\emph{Cross-device association.} We first checked which devices shared a coordinate frame. COVINS-G linked only one of 30 head--wrist pairs (0.96\% coverage, Table~\ref{tab:mocap-main}). All 16 wrist tracks with errors above 10\,m had already crossed this threshold in the input odometry. The sole head--wrist loop closure offered little scope for correction.

Using wrist and elbow bearings, EgoFusion linked all 30 pairs and achieved 94.01\% head--wrist coverage.

\emph{Relative camera pose.} For the one pair linked by COVINS-G, we compared the two systems at shared exposures. EgoFusion achieved lower translation RMSE (7.26 versus 76.67\,cm) and similar rotation RMSE ($3.34^\circ$ versus $3.52^\circ$).

Across all evaluable exposures, EgoFusion achieved a translation RMSE of 5.70\,cm and a rotation RMSE of $3.63^\circ$. Translation RMSE nearly doubled when ESTHER missed the wrist (7.35 versus 3.97\,cm).

For visualization, we aligned the trajectories to Vicon using only the initial head pose. Both wrists closely followed their references during simultaneous head and wrist motion (Fig.~\ref{fig:mocap-trajectories}).

\emph{Temporal alignment.} By matching wrist and elbow motion predicted by wrist VIO to head camera observations, EgoFusion achieved an inter-IMU clock offset MAE of 3.56\,ms relative to Vicon-based references.

\subsection{Device Motion and Wrist Position Estimation}

\subsubsection{Device Motion}
We examined how joint estimation affected each device's trajectory. EgoFusion more than doubled wrist camera coverage relative to VINS-Fusion (94.04\% versus 39.62\%). It also reduced wrist RPE on exposure pairs shared with each baseline. Head camera coverage reached 99.86\%, with RPE similar to that of VINS-Fusion.

\begin{figure}[t]
\centering
\includegraphics[width=\columnwidth]{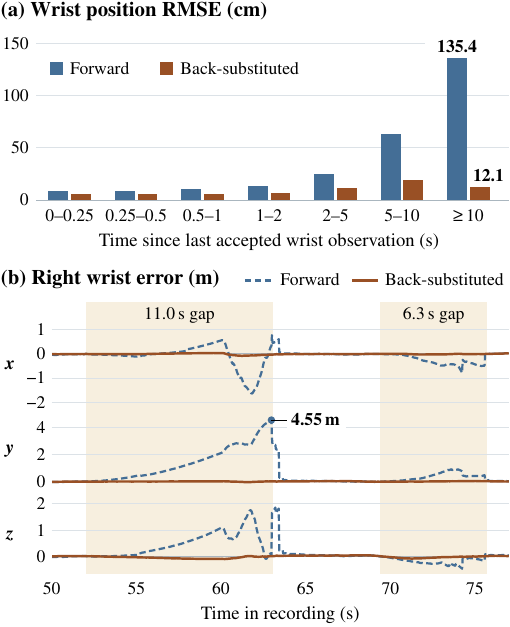}
\caption{(a) Wrist position RMSE versus time since the last accepted wrist observation. (b) Right wrist position errors in the head camera frame. Shading marks gaps in wrist observations.}
\label{fig:mocap-gaps}
\end{figure}

\ifdefined\EgoFusionPlotOnly\else
\begin{figure}[t]
\centering
\fi%
\begingroup%
\definecolor{EFclock}{HTML}{446E96}%
\definecolor{EFwrist}{HTML}{995025}%
\definecolor{EFrule}{HTML}{D9DFE4}%
\definecolor{EFink}{HTML}{22272D}%
\def\EFpoints{%
  0/\textminus 100/8/3.22431/5.39357,%
  1/\textminus 80/9/3.42110/5.47043,%
  2/\textminus 60/11/3.20443/5.27216,%
  3/\textminus 40/12/2.85381/5.55919,%
  4/\textminus 20/14/2.53428/5.19864,%
  5/\textminus 10/15/3.73306/5.39932,%
  6/\textminus 5/15/3.74854/5.16997,%
  7/0/15/3.55864/5.32951,%
  8/5/15/3.56103/5.20302,%
  9/10/15/3.38928/5.25980,%
  10/20/15/3.89060/5.29516,%
  11/40/13/4.70557/5.28368,%
  12/60/13/3.69167/5.28864,%
  13/80/10/3.95613/4.95310,%
  14/100/9/3.57623/4.80569}%
\def\EFdrawChart{%
\begin{tikzpicture}[x=1bp,y=1bp,inner sep=0pt,outer sep=0pt,
  font=\normalfont\rmfamily\fontsize{8.25}{9.3}\selectfont,text=black,
  efpanel/.style={font=\normalfont\rmfamily\bfseries\fontsize{10}{11}\selectfont},
  efhead/.style={font=\normalfont\rmfamily\fontsize{9}{10}\selectfont},
  eftick/.style={font=\normalfont\rmfamily\fontsize{8.1}{8.8}\selectfont},
  line cap=round,line join=round]
  \path[use as bounding box] (0,0) rectangle (244.8,136);
  \colorlet{EFbar}{EFwrist!46}
  \node[efpanel,anchor=west] at (1,130.4) {(a) Both wrists initialized\hspace{3.2bp}{\normalfont\rmfamily\fontsize{8.6}{9.4}\selectfont(out of 15 sequences)}};

  \draw[EFrule,line width=.4bp] (11.4,96.2)--(233.4,96.2);
  \node[efpanel,anchor=west] at (1,86.4) {(b)};
  \draw[EFclock,line width=.95bp] (17,86.4)--(28,86.4);
  \fill[EFclock] (22.5,86.4) circle (1.5bp);
  \node[anchor=west] at (31,86.4) {Offset MAE (ms, left)};
  \draw[EFwrist,line width=.88bp] (118,86.4)--(129,86.4);
  \fill[EFwrist] (122,84.9) rectangle (125,87.9);
  \node[anchor=west] at (132,86.4) {Median wrist RMSE (cm, right)};
  \fill[EFclock!8] (115,24) rectangle (129.8,75.9);
  \foreach \t in {0,2,4,6}{
    \draw[EFrule,line width=.34bp] (11.4,{24+8.65*\t})--(233.4,{24+8.65*\t});
    \node[eftick,anchor=east] at (8.3,{24+8.65*\t}) {\t};
    \node[eftick,anchor=west] at (236.5,{24+8.65*\t}) {\t};
  }
  \foreach \i/\dx/\ct/\mae/\pos [remember=\pos as \prevpos (initially 0)] in \EFpoints {
    \pgfmathsetmacro{\xp}{18.8+14.8*\i}
    \fill[EFclock] ({\xp-4.5},96.2) rectangle ({\xp+4.5},{96.2+1.24*\ct});
    \node[eftick] at (\xp,{101.2+1.24*\ct}) {\ct};
    \ifnum\i>0
      \draw[EFwrist,line width=.88bp]
        ({\xp-14.8},{24+8.65*\prevpos})--(\xp,{24+8.65*\pos});
    \fi
    \fill[EFwrist] ({\xp-1.48},{24+8.65*\pos-1.48}) rectangle ({\xp+1.48},{24+8.65*\pos+1.48});
    \ifnum\i=0
      \node[eftick] at (16.6,16.8) {\dx};
    \else\ifnum\i=7
      \node[eftick] at (\xp,16.8) {\textbf{\dx}};
    \else
      \node[eftick] at (\xp,16.8) {\dx};
    \fi\fi
  }
  \foreach \i/\dx/\ct/\mae/\pos [remember=\mae as \prevmae (initially 0)] in \EFpoints {
    \pgfmathsetmacro{\xp}{18.8+14.8*\i}
    \ifnum\i>0
      \draw[EFclock,line width=.98bp]
        ({\xp-14.8},{24+8.65*\prevmae})--(\xp,{24+8.65*\mae});
    \fi
    \ifnum\i=7
      \fill[EFclock] (\xp,{24+8.65*\mae}) circle (2.08bp);
      \node[eftick,fill=EFclock!8,inner sep=.45bp] at (\xp,{24+8.65*\mae-8.7})
        {\textbf{\pgfmathprintnumber[fixed,precision=2,assume math mode=true]{\mae}}};
    \else
      \fill[EFclock] (\xp,{24+8.65*\mae}) circle (1.52bp);
    \fi
  }
  \node[efhead] at (122.4,5.1) {Clock offset perturbation (ms)};
\end{tikzpicture}%
}%
\ifdefined\EgoFusionPlotOnly\EFdrawChart\else%
  \resizebox{\columnwidth}{!}{\EFdrawChart}%
\fi%
\endgroup%
\ifdefined\EgoFusionPlotOnly\else
\caption{Clock offset sensitivity. MAE covers runs with both wrists initialized. Median per-track wrist RMSE uses exposures shared with the 0\,ms run and excludes three runs with failed refinement.}
\label{fig:clock-sensitivity}
\end{figure}
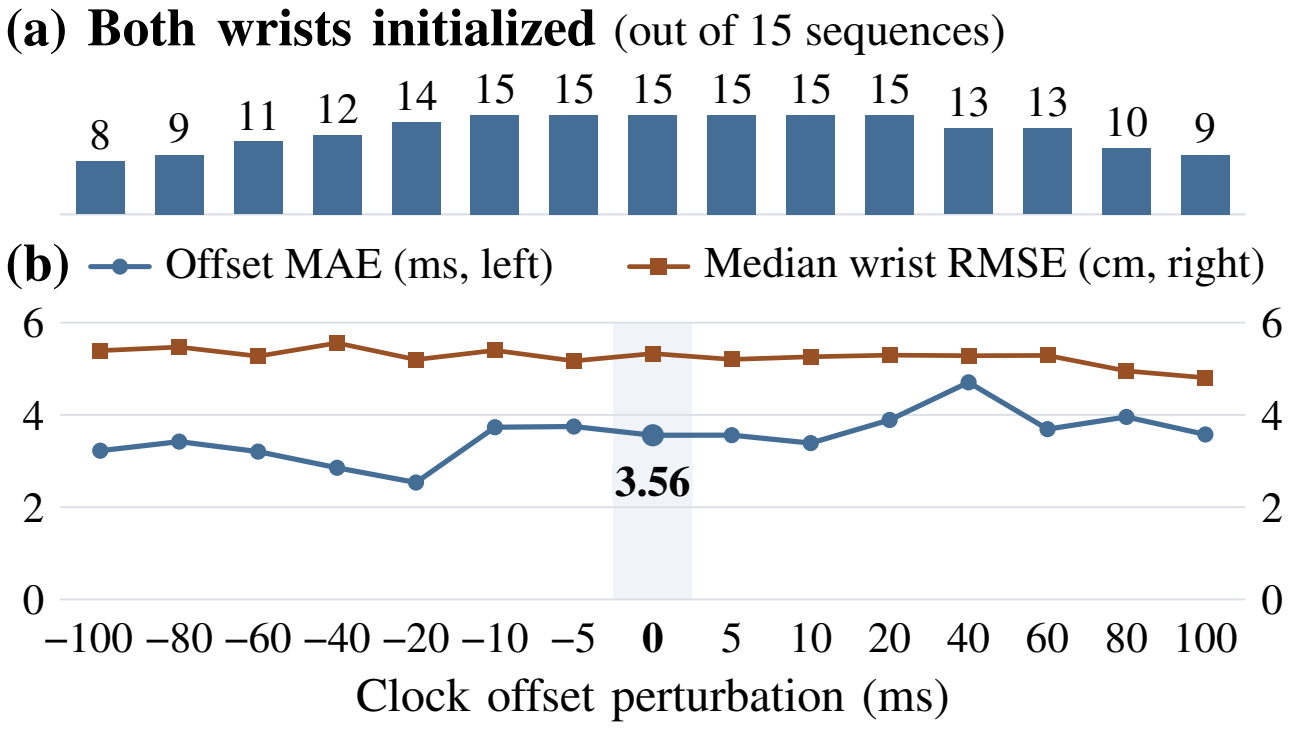
\fi%

\begin{figure}[t]
\centering
\begin{tikzpicture}[x=1pt,y=1pt,font=\normalfont\normalsize,inner sep=0pt]
\foreach \a/\b/\col/\pct/\activity [count=\i from 0] in {
  90.00000/-43.16376/446E96/37.0/{Shelf stocking \& display},
  -43.16376/-118.83897/6DA79F/21.0/{Packing \& wrapping},
  -118.83897/-185.35628/A5C3DD/18.5/{Vehicles, parts \& tools},
  -185.35628/-214.10265/C77C56/8.0/{In-hand manipulation},
  -214.10265/-237.30777/344B60/6.4/{Stock picking \& sorting},
  -237.30777/-251.56280/33807C/4.0/{Cleaning \& upkeep},
  -251.56280/-261.31210/BFC5CB/2.7/{Others},
  -261.31210/-266.29513/995025/1.4/{Object-free movement},
  -266.29513/-270.00000/B1D7C8/1.0/{Carrying loads}}
{
  \definecolor{activityfill}{HTML}{\col}
  \path[fill=activityfill,draw=white,line width=.5pt,line join=round]
    (49,0) -- ++(\a:49pt) arc[start angle=\a,end angle=\b,radius=49pt] -- cycle;
  \pgfmathsetmacro{\rowy}{46-11.5*\i}
  \fill[activityfill] (104,\rowy-2.8) rectangle ++(5.6,5.6);
  \node[anchor=west] at (113,\rowy) {\activity};
  \node[anchor=east] at (244,\rowy) {\pct\%};
}
  \fill[white] (49,0) circle[radius=29pt];
  \node[font=\normalfont\fontsize{8.6}{10}\selectfont] at (49,6.6) {32 recordings};
  \node[font=\normalfont\fontsize{11.3}{13}\selectfont] at (49,-5.8) {6.35~hours};
  \pgfresetboundingbox
  \path[use as bounding box] (-1.33939pt,-51.1275pt) rectangle (243.8pt,50.4924pt);
\end{tikzpicture}
\caption{Estimated share of recording time by activity.}
\label{fig:wild-activities}
\end{figure}
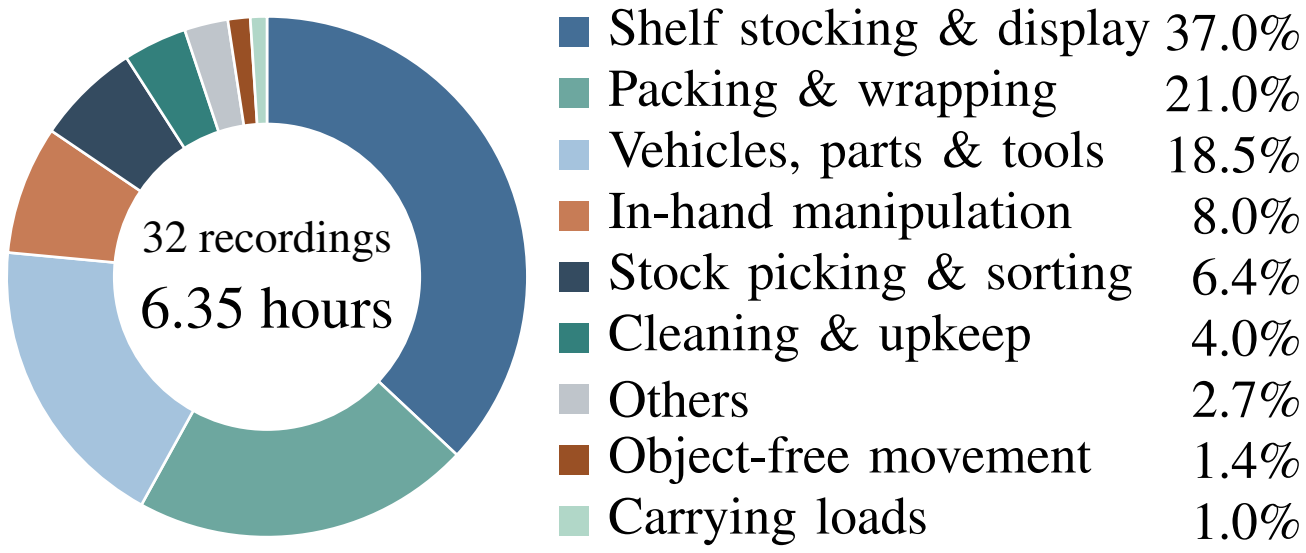

\subsubsection{Wrist Position Estimation}
To assess tracking between detections, we examined wrist--exposure pairs missed by ESTHER. EgoFusion estimated wrist positions for 91.52\% of these pairs via~\eqref{eq:prediction} (14.02\,cm RMSE). Overall coverage was 94.06\% for EgoFusion and 62.12\% for ESTHER. On shared exposures, the respective RMSEs were 5.56 and 5.92\,cm.

\subsection{Ablation and Sensitivity Studies}

Because coverage varied (Table~\ref{tab:mocap-main}), we also compared each variant with the full system on shared exposures.

\subsubsection{Elbow Constraints}
With refinement enabled, we compared runs with and without elbow constraints. Elbow bearings reduced drift most when wrist detections were missing. These exposures accounted for 39\% of shared exposures but 94\% of the reduction in squared translation error. Across all shared exposures, translation RMSE fell from 22.16 to 5.49\,cm with little change in rotation RMSE. Without elbow constraints, three wrist tracks failed the drift check.

\subsubsection{Backward Trajectory Refinement}
We compared forward and refined poses from the same run. Back-substitution reduced drift, allowing more tracks to pass the validity checks. Head--wrist coverage thus rose from 74.37\% to 94.01\% without increasing the number of poses. On shared exposures, translation RMSE fell from 12.74 to 5.45\,cm and rotation RMSE from $4.79^\circ$ to $3.57^\circ$.

Exposures without wrist detections accounted for 86\% of the reduction in squared translation error. The gains were largest during long gaps. After 10\,s without an accepted wrist observation, forward wrist position RMSE exceeded 1\,m. After refinement, it remained below 20\,cm in every bin (Fig.~\ref{fig:mocap-gaps}(a)). In the first 11\,s gap in Fig.~\ref{fig:mocap-gaps}(b), refinement reduced the peak $y$-axis error from over 4\,m to nearly zero.

Elbow bearings can still constrain motion during these gaps. To assess refinement when both joints were unobserved, we examined poses marginalized before either joint reappeared. With clock offsets, calibration, and interpolation nodes fixed, back-substitution reduced translation RMSE from 101.62 to 13.66\,cm.

\subsubsection{Sensitivity to Initial Clock Offsets}
\label{sec:clock-sensitivity}
To simulate synchronization errors, we shifted both nominal clock offsets and their prior centers equally (Fig.~\ref{fig:clock-sensitivity}). Both wrists initialized in all 75 runs at 0, $\pm5$, and $\pm10$\,ms, but in only 17 of 30 at $\pm100$\,ms.

For shifts of 20--100\,ms in either direction, both wrists initialized in 114 of 150 runs. In these runs, online estimation reduced the absolute error for every wrist, lowering MAE from 54.81 to 3.52\,ms. Without perturbation, MAE rose from 1.87 to 3.56\,ms.

Median wrist position RMSE varied little (4.81--5.56\,cm), though one track's RMSE reached 47.98\,cm at $-100$\,ms. Coarse synchronization aids initialization. Once initialized, EgoFusion can correct large residual offsets.

\suppressfloats[t]

\par\endgroup
\setlength{\dbltextfloatsep}{1.2\baselineskip plus 5pt minus 3pt}
\setlength{\dblfloatsep}{7pt plus 1pt minus 1pt}
\setlength{\dbltextfloatsep}{9pt plus 1pt minus 1pt}
\section{In-the-Wild Evaluation}
\label{sec:wild}

To assess tracking robustness in the wild, we recorded workers picking, packing, and restocking goods in supermarkets, warehouses, and factories (Fig.~\ref{fig:wild-activities}). We compared all five methods on 32 recordings totaling 6.35~hours.

\begin{table*}[t]
\centering
\caption{Tracking in the wild (\%). EgoFusion initialized both wrists in all 32 recordings (6.35~hours).}
\label{tab:wild-main}
\small
\setlength{\tabcolsep}{3pt}
\renewcommand{\arraystretch}{1.08}
\newcommand{\wnum}[1]{\makebox[2.4em][r]{#1}}
\newcommand{\wsep}{\noalign{\vskip 1pt\hrule height .32pt\vskip 1pt}}
\begin{tabular*}{\linewidth}{@{\extracolsep{\fill}}l*{9}{c}@{}}
\noalign{\hrule height .8pt\vskip 1pt}
& \multicolumn{3}{c}{Continuous coverage $\,\uparrow$}
& \multicolumn{3}{c}{Excessive displacement rate $\,\downarrow$}
& \multicolumn{3}{c}{Wrist position coverage $\,\uparrow$}\\
\cline{2-4}\cline{5-7}\cline{8-10}
Method & Head & Left wrist & Right wrist & Head & Left wrist & Right wrist & Left wrist & Right wrist & Pooled\\ \wsep
ESTHER & --- & --- & --- & --- & --- & --- & \wnum{84.59} & \wnum{86.71} & \wnum{85.65}\\ \wsep
VINS-Fusion & \wnum{99.67} & \wnum{\textbf{98.15}} & \wnum{\textbf{97.24}} & \wnum{15.62} & \wnum{71.88} & \wnum{62.50} & --- & --- & ---\\
ORB-SLAM3 & \wnum{28.97} & \wnum{0.16} & \wnum{0.06} & \wnum{6.25} & \wnum{\textbf{0.00}} & \wnum{\textbf{0.00}} & --- & --- & ---\\
COVINS-G & \wnum{99.67} & \wnum{97.39} & \wnum{\textbf{97.24}} & \wnum{14.29} & \wnum{75.00} & \wnum{71.43} & --- & --- & ---\\ \wsep
EgoFusion & \wnum{\textbf{99.69}} & \wnum{97.41} & \wnum{96.87} & \wnum{\textbf{0.00}} & \wnum{\textbf{0.00}} & \wnum{\textbf{0.00}} & \wnum{\textbf{98.75}} & \wnum{\textbf{98.67}} & \wnum{\textbf{98.71}}\\
\noalign{\vskip 1pt\hrule height .8pt}
\end{tabular*}
\end{table*}

\begingroup
\setlength{\parskip}{0pt plus 2pt}
\subsection{Evaluation Metrics}

Without ground-truth poses, we evaluated tracking robustness using the following four metrics.

\smallskip
\emph{Continuous coverage.} For each device, we divide the duration of its longest uninterrupted metric trajectory by the full recording duration. Time before initialization counts as uncovered. For EgoFusion, each wrist track starts when that wrist joins the estimator. Tracking loss, missing frames, gaps longer than 1.5 frame intervals, and coordinate frame resets break continuity. We report the median across 32 recordings, assigning zero to recordings without metric output.

\smallskip
\emph{Excessive displacement rate.} Given the limited spatial extent of these indoor tasks, we flag displacements over 100\,m from the first valid position in the same coordinate frame. For each device, we report the fraction of recordings with metric output in which this occurs.

\smallskip
\emph{Initialization time.} We measure the time from the first head camera exposure until both wrists enter the joint estimator.

\smallskip
\begingroup\interlinepenalty=10000\emph{Wrist position coverage.} We report the fraction of wrist--exposure pairs with a 3-D wrist position estimate in the head camera frame. Each wrist counts separately at every head camera exposure, including those before initialization.\par\endgroup

\begin{figure*}[t]
\centering
\resizebox{.915\linewidth}{!}{\input{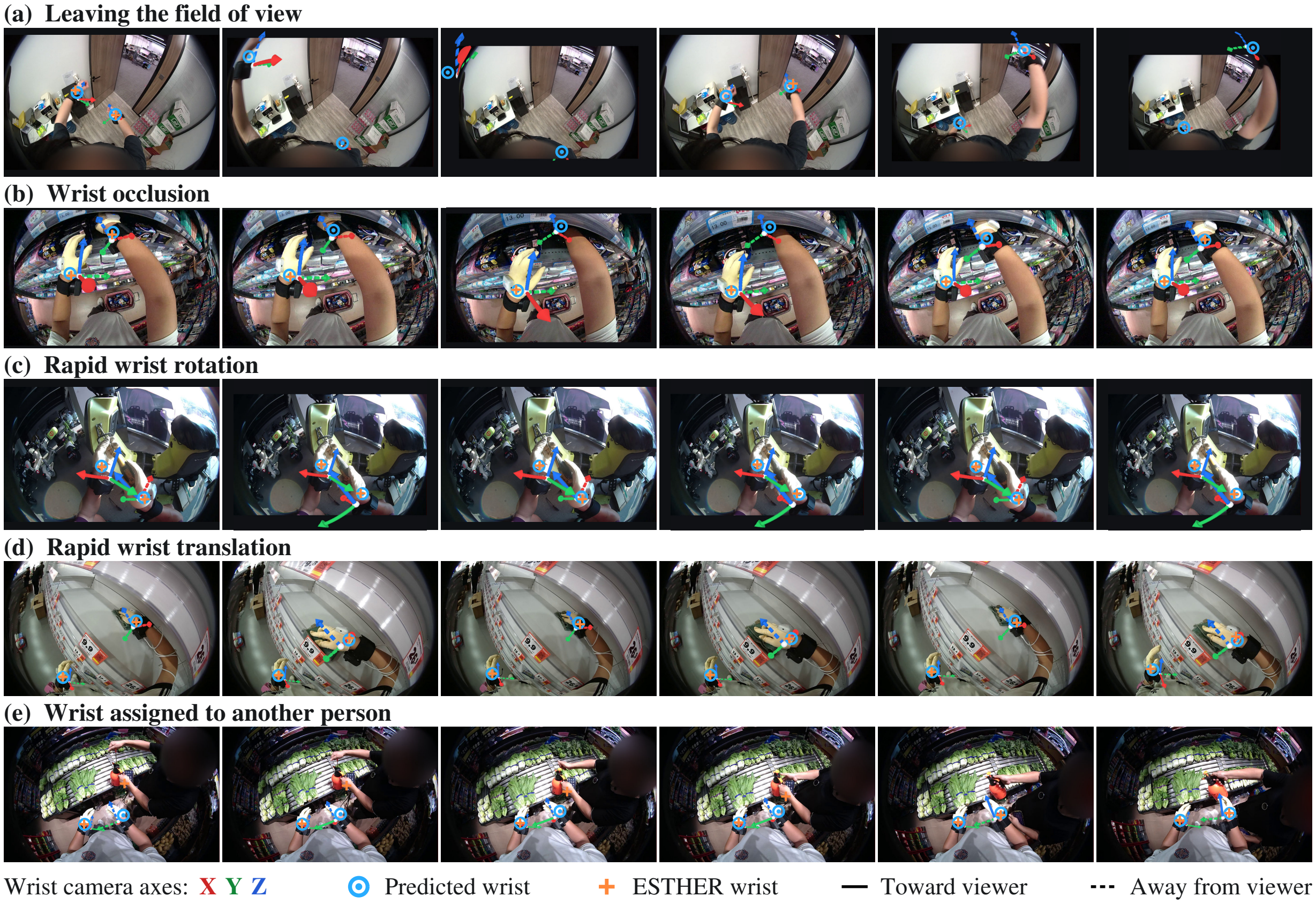}}
\caption{EgoFusion projections and ESTHER detections. Off-image markers show direction only. Clip (a) is from a separate recording. Faces are blurred.}
\label{fig:wild-wrist-exits}
\end{figure*}

\subsection{Quantitative Results}

\begingroup\interlinepenalty=10000
Because continuous trajectories can drift, we examined coverage and displacement together (Table~\ref{tab:wild-main}). Median continuous coverage for EgoFusion was 99.69\% (head), 97.41\% (left wrist), and 96.87\% (right wrist). No displacement exceeded 100\,m before or after refinement.\par\endgroup

\begingroup\interlinepenalty=10000
Median coverage exceeded 97\% for each wrist with VINS-Fusion and the COVINS-G front end. Yet both VINS-Fusion and the optimized COVINS-G trajectories showed wrist displacements over 100\,m in most evaluable recordings. With ORB-SLAM3, neither wrist exceeded 100\,m, but median coverage was below 1\%. Only EgoFusion combined high coverage with no excessive displacement.\par\endgroup

None of the 28 available COVINS-G graphs connected all three devices. EgoFusion initialized both wrists in every recording, taking 11.72\,s on average (median 7.05\,s).

To further assess long-term tracking robustness, we examined the ten longest recordings, each lasting approximately 30\,min. Once initialized, EgoFusion maintained continuous tracking of both wrists until the end of all ten recordings, with no coordinate frame resets on any device.

Pooled wrist position coverage increased from 85.65\% with ESTHER alone to 98.71\% with EgoFusion after refinement, a gain of 13.07 percentage points.

\subsection{Qualitative Results}

To examine how EgoFusion tracks the wrists during rapid motion and when detections are missing or incorrect, we selected five representative clips. We overlaid EgoFusion's wrist projections and ESTHER detections on the head camera images for comparison (Fig.~\ref{fig:wild-wrist-exits}).

EgoFusion tracked the wrist outside the field of view (Fig.~\ref{fig:wild-wrist-exits}(a)) and through occlusion (Fig.~\ref{fig:wild-wrist-exits}(b)). When it reappeared, its projection closely matched the detection.

In Fig.~\ref{fig:wild-wrist-exits}(c), the wrist projection barely moved as the right wrist IMU recorded a peak angular speed of $890.6^\circ/\mathrm{s}$. During wiping (Fig.~\ref{fig:wild-wrist-exits}(d)), the projection followed the detections through about 4 reversals per second. Estimated wrist speed peaked at 0.83\,m/s in this interval.

In Fig.~\ref{fig:wild-wrist-exits}(e), EgoFusion continued to track the wearer's wrist when ESTHER switched to another person's wrist.

These cases illustrate robustness to occlusion, rapid motion, and detection errors. The supplementary video shows the motions in Figs.~\ref{fig:mocap-trajectories} and~\ref{fig:wild-wrist-exits} at normal speed.\par
\endgroup

\begingroup
\setlength{\parskip}{0pt plus 4pt}
\section{Conclusion and Limitations}

We developed EgoFusion, a joint VIO system for spatial and temporal alignment of head and wrist cameras in the wild. It recovers synchronized \mbox{6-DoF} trajectories for all three devices in a common frame without additional on-site setup. Wrist and elbow observations provide kinematic constraints on relative camera poses and clock offsets. Offline back-substitution reduces drift accumulated while both joints are out of view.

We further designed motion capture and in-the-wild experiments to evaluate accuracy and robustness, respectively. On~15~motion capture sequences, head--wrist pose \mbox{RMSEs} were 5.70\,cm in translation and $3.63^\circ$ in rotation. The clock offset MAE was 3.56\,ms. Elbow constraints and back-substitution reduced translational drift most when wrist detections were missing. EgoFusion initialized both wrists in all 32 in-the-wild recordings spanning 6.35~hours. Tracking between detections raised wrist position coverage from 85.65\% with ESTHER alone to 98.71\%.

Although EgoFusion requires no prescribed calibration motion, initialization depends on sufficient wrist motion in view of the head cameras and is sensitive to large errors in the initial clock offsets. Alignment may fail if a wrist camera shifts substantially relative to the forearm.

EgoFusion provides spatially and temporally aligned head and wrist camera trajectories. We hope it will serve as a foundation for three-view hand reconstruction and object pose estimation in the wild.\par
\endgroup

\microtypesetup{activate=true}
\bibliographystyle{IEEEtran}
\bibliography{references,mocap-references}

@misc{VINSFusionSoftware,
 author={{HKUST Aerial Robotics Group}},
 title={{VINS-Fusion}: An Optimization-Based Multi-Sensor State Estimator},
 howpublished={Software repository},
 url={https://github.com/HKUST-Aerial-Robotics/VINS-Fusion}}

@article{Campos2021ORBSLAM3,
 month=dec,
 author={Campos, Carlos and Elvira, Richard and G{\'o}mez Rodr{\'i}guez, Juan J. and Montiel, Jos{\'e} M. M. and Tard{\'o}s, Juan D.},
 title={{ORB-SLAM3}: An Accurate Open-Source Library for Visual, Visual--Inertial, and Multimap {SLAM}},
 journal={IEEE Transactions on Robotics},year={2021},volume={37},number={6},pages={1874--1890},
 doi={10.1109/TRO.2021.3075644}}

@inproceedings{Kareer2024EgoMimic,
 author={Kareer, Simar and Patel, Dhruv and Punamiya, Ryan and Mathur, Pranay and Cheng, Shuo and Wang, Chen and Hoffman, Judy and Xu, Danfei},
 title={{EgoMimic}: Scaling Imitation Learning via Egocentric Video},
 booktitle={IEEE International Conference on Robotics and Automation},
 year={2025}, pages={13226--13233}, doi={10.1109/ICRA55743.2025.11127989}}

@inproceedings{Hoque2025EgoDex,
 author={Hoque, Ryan and Huang, Peide and Yoon, David J. and Sivapurapu, Mouli and Zhang, Jian},
 title={{EgoDex}: Learning Dexterous Manipulation from Large-Scale Egocentric Video},
 booktitle={International Conference on Learning Representations}, year={2026}}

@inproceedings{Ma2024Nymeria,
 author={Ma, Lingni and Ye, Yuting and Hong, Fangzhou and Guzov, Vladimir and Jiang, Yifeng and Postyeni, Rowan and Pesqueira, Luis and Gamino, Alexander and Baiyya, Vijay and Kim, Hyo Jin and Bailey, Kevin and Soriano Fosas, David and Liu, C. Karen and Liu, Ziwei and Engel, Jakob and De Nardi, Renzo and Newcombe, Richard},
 title={{Nymeria}: A Massive Collection of Multimodal Egocentric Daily Motion in the Wild},
 booktitle={European Conference on Computer Vision}, year={2024}, pages={445--465}, doi={10.1007/978-3-031-72691-0_25}}

@inproceedings{Hollidt2024EgoSim,
  author = {Dominik Hollidt and Paul Streli and Jiaxi Jiang and Yasaman Haghighi and Changlin Qian and Xintong Liu and Christian Holz},
  title = {{EgoSim}: An Egocentric Multi-view Simulator and Real Dataset for Body-worn Cameras during Motion and Activity},
  booktitle = {Advances in Neural Information Processing Systems},
  volume = {37},
  year = {2024},
  pages = {106607--106627}, doi = {10.52202/079017-3384}
}

@inproceedings{Wang2024DexCap,
 author={Wang, Chen and Shi, Haochen and Wang, Weizhuo and Zhang, Ruohan and Fei-Fei, Li and Liu, C. Karen},
 title={{DexCap}: Scalable and Portable Mocap Data Collection System for Dexterous Manipulation},
 booktitle={Robotics: Science and Systems}, year={2024}, doi={10.15607/RSS.2024.XX.043}}

@misc{Yang2026KIWI,
 author={Yang, Benjamin C. and Wang, Weiying and Li, Shenggao and Yan, Keming and Wilkinson, Sasha and Wang, Zelin and Yeung, Yip Fun and Sun, Lingfeng},
 title={Kinematic Interface for the Wild: Modular Bimanual Loco-Manipulation Capture from $360^{\circ}$ Cameras Alone},
 year={2026}, howpublished={arXiv:2609.22809}, url={https://arxiv.org/abs/2609.22809}}

@inproceedings{Zhang2025HaWoR,
 author={Zhang, Jinglei and Deng, Jiankang and Ma, Chao and Potamias, Rolandos Alexandros},
 title={{HaWoR}: World-Space Hand Motion Reconstruction from Egocentric Videos},
 booktitle={IEEE/CVF Conference on Computer Vision and Pattern Recognition},
 year={2025}, pages={1805--1815}, doi={10.1109/CVPR52734.2025.00175}}

@inproceedings{Patel2023COVINSG,
 author={Patel, Manthan and Karrer, Marco and B{\"a}nninger, Philipp and Chli, Margarita},
 title={{COVINS-G}: A Generic Back-end for Collaborative Visual-Inertial {SLAM}},
 booktitle={IEEE International Conference on Robotics and Automation}, year={2023},
 pages={2076--2082}, doi={10.1109/ICRA48891.2023.10160938}}

@inproceedings{Qin2018TemporalCalibration,
 author={Qin, Tong and Shen, Shaojie},
 title={Online Temporal Calibration for Monocular Visual-Inertial Systems},
 booktitle={IEEE/RSJ International Conference on Intelligent Robots and Systems},
 year={2018}, pages={3662--3669}, doi={10.1109/IROS.2018.8593603}}

@misc{EgoReal,
 author={Qu, Hairong and Ma, Hongyu and Zhao, Shiqi and Shi, Kai and Zhang, Hai and Yin, Peng},
 title={{EgoReal}: Scaling Egocentric {3D} Human Pose Estimation in the Wild},
 year={2026}, howpublished={arXiv:2612.26540}, url={https://arxiv.org/abs/2612.26540}}

@misc{Ma2026ESTHER,
 author={Ma, Hongyu and Qu, Hairong and Zhao, Shiqi and Yang, Yongsong and Yin, Peng},
 title={{ESTHER}: Egocentric Stereo Hand Estimation and Reconstruction in the Wild},
 year={2026}, howpublished={arXiv:2609.34817},
 url={https://arxiv.org/abs/2609.34817}, doi={10.48550/arXiv.2609.34817}}

@misc{Zhou2026TouchAnything,
 author={Zhou, Jianyi and Gao, Ziteng and Hong, Feiyang and Liu, Zirui and Zhang, Guannan and Dai, Weisheng and Zhen, Ruichen and Lyu, Chuqiao and Wu, Haotian and Mao, Yinian and Wang, Xushi and Jiang, Yuxiang and Ding, Wenbo and Yang, Shuo},
 title={{TouchAnything}: A Dataset and Framework for Bimanual Tactile Estimation from Egocentric Video},
 year={2026}, howpublished={arXiv:2605.13083}, url={https://arxiv.org/abs/2605.13083}}

@article{Qin2018VINS,
 month=aug,
 author={Qin, Tong and Li, Peiliang and Shen, Shaojie},
 title={{VINS-Mono}: A Robust and Versatile Monocular Visual-Inertial State Estimator},
 journal={IEEE Transactions on Robotics}, year={2018}, volume={34}, number={4},
 pages={1004--1020}, doi={10.1109/TRO.2018.2853729}}

@article{Dellaert2017Graphs,
 author={Dellaert, Frank and Kaess, Michael},
 title={Factor Graphs for Robot Perception},
 journal={Foundations and Trends in Robotics}, year={2017}, volume={6},
 number={1--2}, pages={1--139}, doi={10.1561/2300000043}}

@inproceedings{Banerjee2025HOT3D,
 author={Prithviraj Banerjee and Sindi Shkodrani and Pierre Moulon and Shreyas Hampali and Shangchen Han and Fan Zhang and Linguang Zhang and Jade Fountain and Edward Miller and Selen Basol and Richard Newcombe and Robert Wang and Jakob Julian Engel and Tomas Hodan},
 title={{HOT3D}: Hand and Object Tracking in {3D} from Egocentric Multi-View Videos},
 booktitle={IEEE/CVF Conference on Computer Vision and Pattern Recognition}, year={2025},
 pages={7061--7071}, doi={10.1109/CVPR52734.2025.00662}}

@inproceedings{Ohkawa2023AssemblyHands,
 author={Takehiko Ohkawa and Kun He and Fadime Sener and Tomas Hodan and Luan Tran and Cem Keskin},
 title={{AssemblyHands}: Towards Egocentric Activity Understanding via {3D} Hand Pose Estimation},
 booktitle={IEEE/CVF Conference on Computer Vision and Pattern Recognition}, year={2023},
 pages={12999--13008}, doi={10.1109/CVPR52729.2023.01249}}

@misc{Li2026TouchScale,
 author={Dayou Li and Hao Wang and Qianqian Yang and Zihao Zhu and Haoquan Fang and Ziyao Zeng and others},
 title={{TouchScale}: 500 Hours of Human Vision and Touch for Visual-Tactile Learning},
 howpublished={arXiv:2610.10288}, year={2026},
 url={https://arxiv.org/abs/2610.10288}}

@misc{Wei2026HiFiUMI,
 author={{Simple AI} and Yuteng Wei and Jinming Ma and Jiawei Wang and Weitao Zhou and Yushen Zuo and Ke Rui and others},
 title={{HiFi-UMI}: Learning Deployable Manipulation Policies from High-Fidelity {UMI} Data Alone},
 howpublished={arXiv:2607.25895}, year={2026},
 url={https://arxiv.org/abs/2607.25895}}

@article{Schmuck2019CCM,
 month=jun,
 author={Patrik Schmuck and Margarita Chli},
 title={{CCM-SLAM}: Robust and Efficient Centralized Collaborative Monocular Simultaneous Localization and Mapping for Robotic Teams},
 journal={Journal of Field Robotics}, year={2019},
 volume={36}, number={4}, pages={763--781}, doi={10.1002/rob.21854}}

@inproceedings{Schmuck2021COVINS,
 author={Patrik Schmuck and Thomas Ziegler and Marco Karrer and Jonathan Perraudin and Margarita Chli},
 title={{COVINS}: Visual-Inertial {SLAM} for Centralized Collaboration},
 booktitle={IEEE International Symposium on Mixed and Augmented Reality Adjunct}, year={2021},
 pages={171--176}, doi={10.1109/ISMAR-Adjunct54149.2021.00043}}

@article{Leutenegger2015OKVIS,
 month=mar,
 author={Stefan Leutenegger and Simon Lynen and Michael Bosse and Roland Siegwart and Paul Furgale},
 title={Keyframe-Based Visual--Inertial Odometry Using Nonlinear Optimization},
 journal={The International Journal of Robotics Research}, year={2015},
 volume={34}, number={3}, pages={314--334}, doi={10.1177/0278364914554813}}

@article{Forster2017Preint,
 month=feb,
 author={Christian Forster and Luca Carlone and Frank Dellaert and Davide Scaramuzza},
 title={On-Manifold Preintegration for Real-Time Visual--Inertial Odometry},
 journal={IEEE Transactions on Robotics}, year={2017},
 volume={33}, number={1}, pages={1--21}, doi={10.1109/TRO.2016.2597321}}

@article{Kaess2012ISAM2,
 month=feb,
 author={Michael Kaess and Hordur Johannsson and Richard Roberts and Viorela Ila and John J. Leonard and Frank Dellaert},
 title={{iSAM2}: Incremental Smoothing and Mapping Using the {Bayes} Tree},
 journal={The International Journal of Robotics Research}, year={2012},
 volume={31}, number={2}, pages={216--235}, doi={10.1177/0278364911430419}}

@inproceedings{Sturm2012RPE,
 author={J{\"u}rgen Sturm and Nikolas Engelhard and Felix Endres and Wolfram Burgard and Daniel Cremers},
 title={A Benchmark for the Evaluation of {RGB-D SLAM} Systems},
 booktitle={IEEE/RSJ International Conference on Intelligent Robots and Systems}, year={2012},
 pages={573--580}, doi={10.1109/IROS.2012.6385773}}

@inproceedings{Zhang2018Trajectory,
 author={Zichao Zhang and Davide Scaramuzza},
 title={A Tutorial on Quantitative Trajectory Evaluation for Visual(-Inertial) Odometry},
 booktitle={IEEE/RSJ International Conference on Intelligent Robots and Systems}, year={2018},
 pages={7244--7251}, doi={10.1109/IROS.2018.8593941}}

@inproceedings{Baulig2019Egocentric,
 author={Baulig, Gerald and Gulde, Thomas and Curio, Crist{\'o}bal},
 title={Adapting Egocentric Visual Hand Pose Estimation Towards a Robot-Controlled Exoskeleton},
 booktitle={Computer Vision -- {ECCV} 2018 Workshops},
 year={2019}, pages={241--256}, doi={10.1007/978-3-030-11024-6_16}}

@misc{Suzuki2026EgoWrist,
 author={Suzuki, Naru and Ohkawa, Takehiko and Ikehata, Satoshi and Sato, Yoichi and Kurita, Shuhei},
 title={{EgoWrist}: Reconstructing World-Space Hand Interaction from Head and Wrist Videos},
 year={2026}, howpublished={arXiv:2612.22525},
 url={https://arxiv.org/abs/2612.22525}}

@misc{Zuo2026CoMaR,
  author = {Jia Zuo and Tianhao Long and Yuyang Cai and Shiqi Pan and Junyi Chen and Jitong Li and Bo Huang and Jiazheng Liao and Meiqiang Shi and Zhengpeng Zhai and Wenjun Chen and Wensheng Wang and Chuanyu Li and Shuyi Wu and Wenguang Wang},
  title = {{CoMaR}: Collecting Contact Map Representation for Cross-Embodiment Dexterous Manipulation},
  howpublished = {arXiv:2612.22294},
  year = {2026},
  url = {https://arxiv.org/abs/2612.22294}
}

@misc{DeTone2026NymeriaPlus,
  author = {Daniel DeTone and Federica Bogo and Eric-Tuan Le and Duncan Frost and Julian Straub and Yawar Siddiqui and Yuting Ye and Jakob Engel and Richard Newcombe and Lingni Ma},
  title = {{NymeriaPlus}: Enriching {Nymeria} Dataset with Additional Annotations and Data},
  howpublished = {arXiv:2603.18496},
  year = {2026},
  url = {https://arxiv.org/abs/2603.18496}
}

@inproceedings{Wen2024Mutual,
  author = {Xiangyong Wen and Yingjian Wang and Xi Zheng and Kaiwei Wang and Chao Xu and Fei Gao},
  title = {Simultaneous Time Synchronization and Mutual Localization for Multi-robot System},
  booktitle = {IEEE International Conference on Robotics and Automation},
  year = {2024},
  pages = {2603--2609},
  doi = {10.1109/ICRA57147.2024.10610915}
}

@misc{Lu2026CTRIO,
  author = {Jiadong Lu and Zhehan Li and Tao Han and Miao Xu and Jiajun Lv and Chao Xu and Yanjun Cao},
  title = {Parallel Reference-Centric Continuous-Time Relative Localization with Augmented Clamped Non-Uniform {B}-Splines},
  howpublished = {arXiv:2602.22006},
  year = {2026},
  url = {https://arxiv.org/abs/2602.22006}
}

@article{Xu2024DualVIO,
 month=aug,
  author = {Jianxiang Xu and Soo Jeon},
  title = {A New Tightly-Coupled {Dual-VIO} for a Mobile Manipulator With Dynamic Locomotion},
  journal = {IEEE/ASME Transactions on Mechatronics},
  volume = {29},
  number = {4},
  pages = {2929--2937},
  year = {2024},
  doi = {10.1109/TMECH.2024.3400918}
}

@IEEEtranBSTCTL{EgoFusionBibStyle,
  CTLuse_forced_etal = {yes},
  CTLmax_names_forced_etal = {6},
  CTLnames_show_etal = {1}
}
\end{document}